\documentclass[
  aip,
  amsmath,amssymb,
  reprint,
  onecolumn
]{revtex4-1}

\usepackage[margin=1in]{geometry}
\usepackage{graphicx}
\graphicspath{ {./figures/} }
\usepackage{subcaption}
\usepackage{amsmath}
\usepackage{color}

\usepackage{hyperref}
\usepackage{array}

\preprint{ACM Tech. Brief}
\makeatletter
\def\@email#1#2{%
  \endgroup
  \patchcmd{\titleblock@produce}
    {\frontmatter@RRAPformat}
    {\frontmatter@RRAPformat{\produce@RRAP{*#1\href{mailto:#2}{#2}}}\frontmatter@RRAPformat}
    {}{}
}%
\makeatother

\begin{document}

\title[Accelerating Streaming Data for AI]{Accelerating Streaming Data for AI with an Intelligent Memory Fabric}


\author{John Clunan}
\affiliation{Ultrata, LLC, Vienna, VA, USA}
\author{Jim Torelli}
\affiliation{Ultrata, LLC, Vienna, VA, USA}

\author{Luca Scomparin}
\affiliation{SLAC National Accelerator Laboratory, Menlo Park, CA, USA}
\author{Benjamin Mencer}
\affiliation{Leland Stanford Jr. University, Stanford, CA, USA}
\affiliation{SLAC National Accelerator Laboratory, Menlo Park, CA, USA}

\author{Larry Reback}
\affiliation{Ultrata, LLC, Vienna, VA, USA}

\author{Ryan Coffee}
\email{coffee@slac.stanford.edu}
\affiliation{SLAC National Accelerator Laboratory, Menlo Park, CA, USA}

\date{\today}

\begin{abstract}

Modern streaming AI systems used for live operation are often constrained at the data ingestion layer even before arriving at the inference layer where the computational research community has devoted substantially more attention to model-serving optimizations.
We aim to address the data movement and write-path bottlenecks that determine whether the time-relevant data reaches the inference acceleration stage with sufficient throughput and determinism to be used in real-time decision support situations. 
We present performance results from benchmark tests of an Intelligent Memory Fabric that sustains up to 2 orders of magnitude higher image ingestion rate than the conventional baseline, achieving over 200,000 frames per second. 
This fabric is based on a 
post-quantum cryptographic (PQC) zero-trust architecture that consumes as low as 3 $\mu\mathrm{s}$ write latency. 
This alleviates the data movement bottlenecks that have constrained enterprise inference deployments and can also extend the service life of existing memory infrastructure. 
Collectively, these capabilities provide a foundational infrastructure for high rate data ingestion for streaming AI at enterprise scale. 
\end{abstract}

\maketitle


\section{Introduction}
The assumption underlying most streaming AI architectures---where data arrives continuously from sensors, market feeds, or scientific detectors---is that data can be accepted, organized, and served to inference engines at the rate it is produced. 
In practice, however, the ingestion path is frequently the first place where that assumption breaks down. 
A benchmarking study of ML inference in stream processing systems presented at EDBT 2024 \cite{1}, found that stream processors vary considerably in how they handle batching, asynchronous requests, back pressure, and state management, and that even for inference-serving tools in the same category of performance can vary greatly--sometimes defying intuition. 
That study framed the problem as a design-space dilemma: developers must either embed models in streaming operators with high engineering cost and resource contention, or they must forward requests to external serving frameworks with increased latency overhead.   
Neither path directly addresses ingestion throughput itself---the rate at which new structured data can be accepted and made available to downstream inference before it becomes inaccurate or irrelevant.

The elapsed time between an event occurring and that event becoming available to an AI model is a latency metric of relevancy, which is colloquially referred to as ``data freshness.''\cite{2}\cite{7} 
For AI agents that support live streaming predictive systems such as autonomous fraud detection, retrieval-augmented generation, and adaptive control, relevancy becomes more than a quality metric it becomes a requirement for correctness.\cite{7} 
As Confluent's analysis \cite{2} of real-time AI stream processing argues, a Retrieval-Augmented Generation (RAG) system with a 24-hour update cycle delivers low user trust for operational queries while streaming-updated context with sub-minute ``freshness'' produces materially fewer hallucinations, e.g. more relevant responses. 

Research consistently identifies a structural mismatch between ingestion capacity and model consumption as the dominant end-to-end AI pipeline failure mode. 
A particular demonstration at Meta \cite{8} showed that data storage and ingestion infrastructure can consume more power than GPU training with online ingestion bandwidth requirements growing at twice the rate of compute. 
Researchers at Argonne National Laboratory formalized this as a streaming feasibility problem in Ref.~\cite{20}, showing that worst-case congestion can increase transfer completion time by an order of magnitude at LCLS-II data rates.
Research at the University of Texas at Austin \cite{21} showed that matching ingestion throughput to LLM inference demand at production scale requires compute resources that are economically infeasible without architectural intervention.

No environment makes the ingest challenge more concrete than SLAC's Linac Coherent Light Source II. 
The LCLS-II upgrade has already brought the facility from its historical 120 pulses per second by nearly three orders of magnitude to 93 thousand pulses per second with a potential steady-state operation of either 929k pulses per second continuously into a single end station or a continuous raster multiplex operation with 93k pulses per second into each of 10 end-stations running concurrently.
In the case of 10 parallel experimental campaigns, the ability to flow streaming data into a shared computing facility SLAC Shared Scientific Data Facility (S3DF) \cite{S3DF} will require secure partitioning of the high performance data ingestion pipelines.
We note that the IMF is based upon a zero-trust architecture that enables object-level security and encryption key rotation for enhanced user-space isolation even in shared addressable memory spaces.
The raw data production upon full scale operation of LCLS-II would equate to terabytes per second, equivalent to ingesting approximately 1,000 full-length movies per second and analyzing every frame. \cite{4} 
In analogy to autonomous vehicles, relevancy of the ingestion stream of a so called batch-size-one system equates to real-time reasoning though a crowded city street, one cannot analyze a batch of images and then warn of a pedestrian it should have avoided ten images ago.
This makes SLAC's Sandbox for Streaming AI (S3AI) an important credibility venue for evaluating ingestion pipeline performance and, in the case presented here, a bench test of a data management layer that accepts and exposes data that matches the extreme acquisition and decision rates for relevancy across the scientific user facility and emerging energy technology domains. \cite{3,9}

The Hierarchical Data Format version 5 (HDF5), is a dominant serialized storage format in a number of scientific computing environments including at SLAC. \cite{10} 
While HDF5 provides flexible metadata attachment, portable data organization, and high-level APIs well matched to simulation and detector workloads, its sequential file write path is bounded by operating-system page cache behavior and kernel I/O overhead. \cite{10} 
Collaborations among the HDF Group, academia, and the national labs have pursued optimizations to the library that improve parallel I/O performance at scale. \cite{11} 
However, the fundamental constraint facing streaming workloads is the sustained sequential ingestion at high frame rates within per-frame latency constraints---constraints that are particularly challenging to maintain with page-cache-mediated write paths.  
Although this work focuses on inference, even minibatch-based training can be constrained by input bandwidth: prior work shows that, under a 1 GiB/s input-bandwidth limit, fetching the next training batch can take longer than accelerator computation.%
\cite{12,24,25}


Memory-centric computing aims to move the write path much closer to physical memory for AI workloads. 
Near-memory computing architectures achieve nearly two orders of magnitude higher throughput than processor-memory baselines by sharply reducing internal data movement. 
Research from Lund University \cite{13} motivates near-memory computing for so called ``edge AI'' to alleviate the data movement between processors and memory, reducing system cost.  
By tightly coupling local memory, approximate processing, and near-memory execution, one unlocks compact, high-throughput AI hardware.  
Another study on overflow-free compute memories for edge AI acceleration showed that locating the processing inside or very close to storage minimizes data access bottlenecks and enables highly parallel computation patterns. \cite{14} 
This von Neumann bottleneck---the bandwidth constraint imposed by physically separating processor and memory---is explicitly identified in the near-memory computing literature as the primary constraint on data-centric workloads like AI inference. \cite{15}

Stateful transformer inference for streaming workloads shows that streaming inference has a fundamentally different performance profile than query-driven inference services. \cite{16} 
In streaming workloads, the data prefix changes with every new frame and cache hit rates approach zero.  
This makes the write-path latency the dominant constraint rather than model arithmetic. \cite{16}  
Streaming and batch pipelines are not performance variants of the same architecture but rather are distinct design paradigms whereby streaming inference an AI model must act upon the current state of a changing environment. \cite{17} 
This design principle matches that also of Exascale AI architectures whereby model arithmetic becomes cheaper and data rates rise and so the systems-level bottleneck migrates toward data movement and write-path throughput. \cite{15}

In this manuscript, we specifically address the data movement and write-path bottlenecks in order to highlight the use of so called ``Intelligent Memory Fabric'' (IMF) for accelerating inference in real-time decision support situations.
We present results that sustain over 200,000 frames per second, up to 2 orders of magnitude improved image ingestion rates as compared to conventional baseline.
This is done with an IMF fabric that is based on a PQC 
zero-trust architecture that consumes as low as 3 $\mu\mathrm{s}$ write latency. 
Not only does this write latency alleviate data movement bottlenecks, it can also help to extend the service life of existing memory infrastructure given the performance boost enabled even with previous generation commodity hardware. 
This work therefore provides a foundational infrastructure for very high rate data ingestion in streaming AI. 

\section{Method}
\subsection{Benchmark Design}

The benchmark uses a storage replay architecture in which an LCLS-II relevant data set consisting of example images produced by the so-called CookieSimSlim \cite{23}, a lite weight simulation code surrogate for experimental results of attosecond angular streaking \cite{Nick2018}.
The simulation fills a deterministic buffer with images before timing begins. \cite{23} 
This deterministic buffer we call a ``fixture'' and refers to the tamper resistant test structure that provides a fixed, consistent state and environment for running tests reliably and repeatedly. 
Both the baseline test case and the IMF case replay that identical buffer during the measurement window, thus removing the detector simulation from the measurement, isolating the write-path backend as the sole variable under test. 
Such a design addresses the methodological failure that Crayfish and similar benchmarking research identify, i.e.~when two legs of a comparison perform different amounts of upstream work inside the timing window, the measured ratio reflects CPU and generation cost rather than the storage property of interest. \cite{1}

\begin{figure}[ht]
    \centering
       \includegraphics[clip,width=0.75\linewidth]{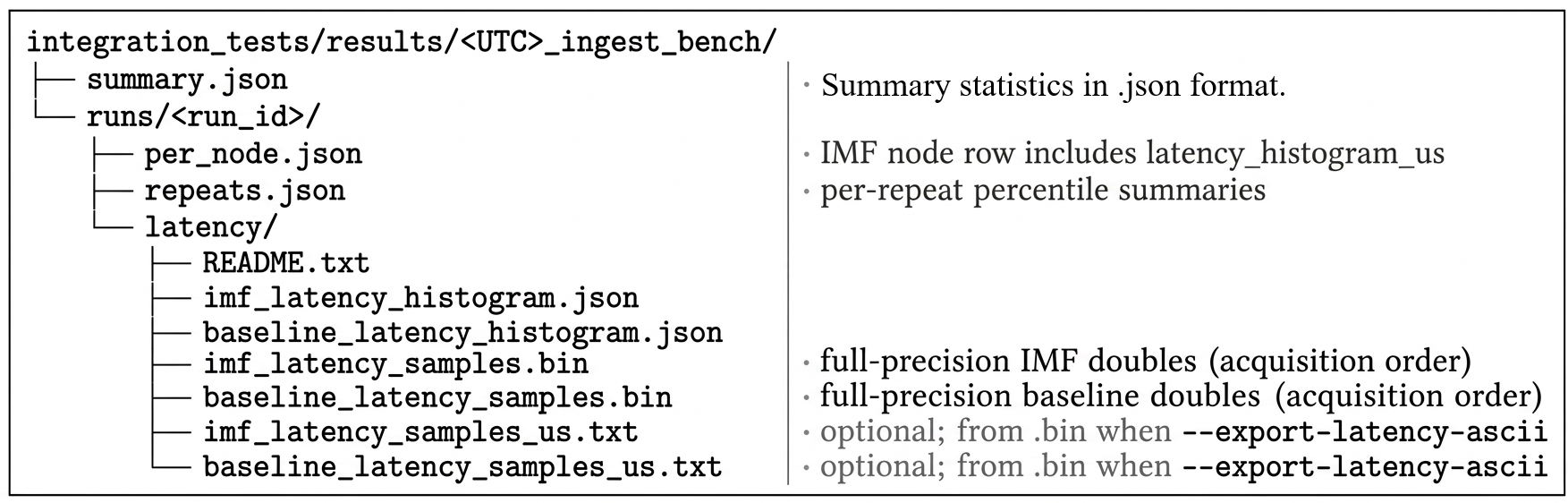}\\
    \caption{Final output directory structure of test results.}
    \label{fig:filestructure}
\end{figure}

\begin{table}[t]
    \centering
    \begin{tabular}{l|l}
         Test Artifacts & Description \\
         \hline
         \texttt{summary.json} & Summary statistics in .json format\\
         \texttt{scenario.yaml} & A record of the exact settings for one benchmark \\
         &run, so the run can be reproduced\\
         \texttt{per\_node.json} & Characteristics of each worker instantiated during \\
         &a run, including identity, timing, throughput, outcome, \\
         &provenance, created artifacts.\\
         \texttt{artifact-manifest.json} & A secure manifest of the files that each workers generates.\\
         &Provides provenance for files generated by workers.\\
         \texttt{repeats.json} & Contains aggregated data from test runs.\\
         
    \end{tabular}
    \caption{Execution artifacts for the tests.}
    \label{tab:artifacts}
\end{table}
Another concern that benchmarking research in streaming systems consistently raises that we address here is performance claims without reproducible execution context. \cite{16} 
Each run emits a set of log files as detailed in Table \ref{tab:artifacts} that details of the per run data including performance metrics and raw samples as a file structure organized as shown in Figure \ref{fig:filestructure}. 
The per-repeat artifacts in \texttt{repeats.json} including adapter identity, fixture checksum agreement across both legs, and headline-eligibility status. 
This structure preserves verifiability of adapter identity, workload provenance, and aggregation policy without relying on unverifiable statements or assumptions. 

The baseline case is memory-mapped and then writes that into HDF5 files that mirror CookieSimSlim's native layout, with 256 frames per file as the default batch size reflecting CookieSimSlim's production configuration. 
Page-cache writes without fsync defines when a write is successful and how it is synchronized to a durable system of record; this represents the best-case OS-mediated HDF5 path.
A test harness is constructed to flow structured data payloads directly into the IMF object memory space. 
A mandatory one-frame pre-flight smoke check verifies that the correct IMF adapter is being used to generate payloads before any measured window opens---if the adapter resolves to the UCS S3 fallback, the harness hard-fails with exit code 3.

\begin{figure}[ht]
    \centering
a.\\
       \includegraphics[clip,width=0.75\linewidth]{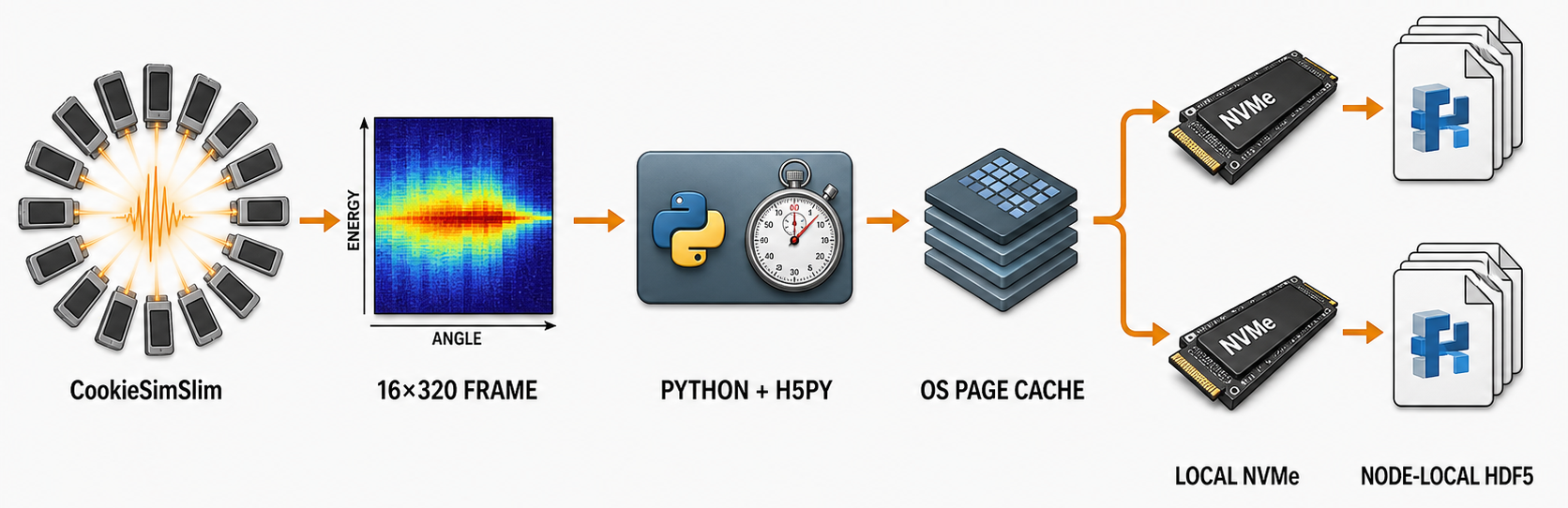}\\
b.\\
        \includegraphics[clip,width=0.75\linewidth]{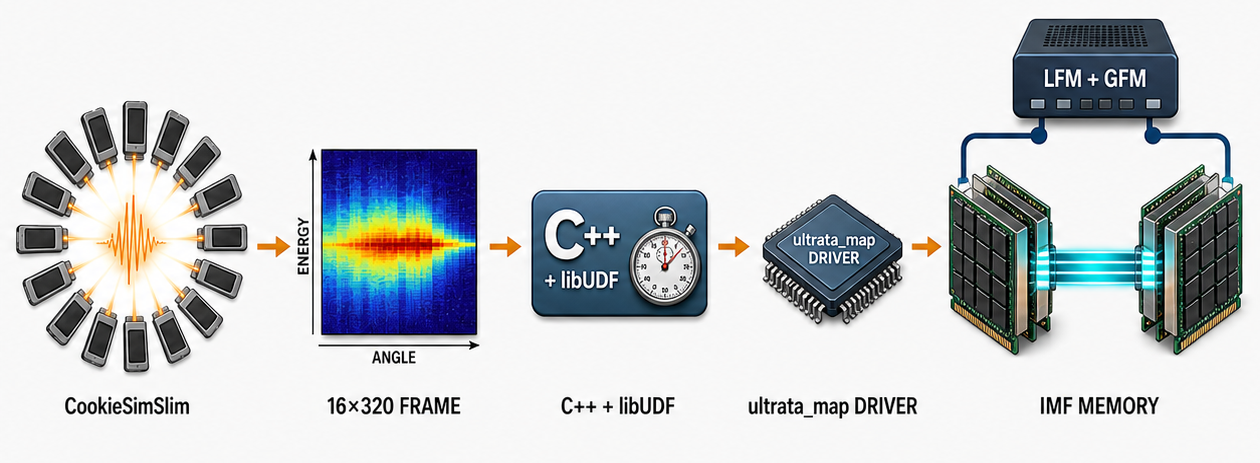}
    \caption{Testing harness configurations for baseline (a) and IMF (b).}
    \label{fig:1}
\end{figure}

The canonical workload uses the parameters of Table \ref{tab:parameters} and the hardware system specifications are listed in Table \ref{tab:test_hardware}.
\begin{table}[htbp]
    \caption{Workload parameters.} 
    \label{tab:parameters}
    \centering
    \begin{tabular}{l|l}
            \textbf{Parameter} & \textbf{Value} \\  
            \hline
            Frame shape (canonical) & 16x320 (16 angles, 320 energies) \\
            Bytes per frame & 20,480 \\
            Unique frames in fixture & 1,000,000 \\
            Measured duration (claim mode) & 30 seconds \\
            Warm up period & 0 seconds \\
            Repeats (claim mode) & 3 \\
            Pool slots (headline mode) & 1,000(VM) \\
    \end{tabular}
\end{table}

\begin{table}[ht]
  \caption{Test Hardware Specifications.}
  \label{tab:test_hardware}
  \centering
  \begin{tabular}{l|c|c}
    \textbf{Component / Setting} & \textbf{Ultrata Lab} & \textbf{SLAC S3AI Host}\\
    \hline
    Form             & KVM guest (under ultrata-kvm)                    & Bare-metal rack server \\
    Model            & QEMU/KVM                                         & Penguin Relion XE4118GT \\
    OS / kernel      & Rocky 9.7, 5.14.0-611.47.1.el9\_7               & Rocky 9.7, same kernel \\
    CPU              & 4 vCPU, Xeon E5-2697A & 2$\times$ Xeon Gold 6248 @ 2.50 GHz\\
                    &  v4 @2.60 GHz (QEMU string)&                (turbo 3.9 GHz) \\
    Cores / SMT      & 4 $\times$ 1 thread                              & 40 cores, SMT off \\
    NUMA             & 1 node                                           & 2 sockets; Linux RAM is node 0 only \\
    SIMD             & AVX2                                             & AVX2 + AVX512 \\
    Linux RAM        & 5.5 GiB                                          & 258 GiB \\
    Installed DRAM   & $\sim$8 GiB guest                                & 768 GB (12$\times$ 64 GB DDR4 2666 MT/s) \\
    IMF aperture     & 2 GiB at 6 GiB (\texttt{memmap=2G!6G})           & 502 GiB at 266 GiB (\texttt{mem=266G}) \\
    System disk      & 120G virtio-blk, rotational backing              & 1.5 TB NVMe + 1.4TB /home \\
    NIC              & virtio-net                                       & 100 GbE ConnectX-5 + 1 GbE X550 \\
    GPU              & none                                             & Tesla P4 (no nvidia-smi) \\
    IMF services     & lfm / imf-ucs / node-agent active                & lfm / imf-ucs / node-agent active 
  \end{tabular}
\end{table}

\section{Results}
The summary statistics of our results for single-node rolling-pool head-to-head runs on the SLAC S3AI bare-metal host and the results for the Ultrata in-house lab are shown in Table \ref{tab:performance}.

\begin{table}[b]
        \caption{Results for the Single-Node Rolling-Pool Head-to-Head Performance on a SLAC S3AI Rocky 9.7 bare-metal host versus the Ultrata Lab Rocky 9.7 virtual machine instance. Three repeats for the IMF results fell within a 0.82\% coefficient of variation for the SLAC-S3AI case and within 0.31\% for the Ultrata VM case. For the case of the Ultrata Lab VM instance, the IMF leveraged \texttt{libudfdirect} and the baseline used HDF5 page-cache.
        }
  \centering
  \label{tab:performance}
    \begin{tabular}{lcccc}
         & \textbf{FPS}  & \textbf{p50 Latency} & \textbf{p99 Latency} & \textbf{Throughput} \\
         & [k frames/s]  & [$\mu$s] & [$\mu$s] & [GB/s]\\
         \hline
         \textbf{SLAC Host} &&&& \\
         \hspace{5mm}\textbf{IMF} & 263.5 & 3.55 & 4.47 & 5.4 \\
         \hspace{5mm}\textbf{Baseline}& 3.37 & 274 & 320 & 0.069 \\
         \hline
         \textbf{Ultrata Lab VM} &&&&\\
         \hspace{5mm}\textbf{IMF} & 247.6 & 3.5 & 13.7 & 5.07 \\
         \hspace{5mm}\textbf{Baseline} & 1.9 & 445.0 & 937.0 & 0.0397 \\
         \hline
   \end{tabular}
\end{table}

\begin{figure}[ht]
    \centering
    \begin{subfigure}{0.37\textwidth}
        \includegraphics[width=\linewidth]{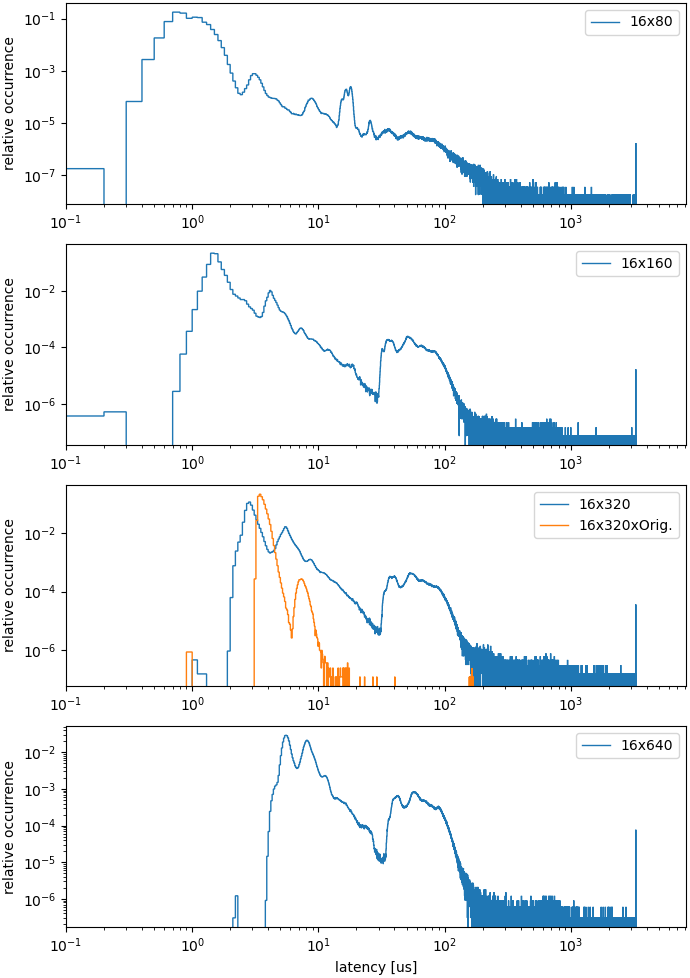}
        \caption{IMF results.\label{fig:IMFlatencies}}
    \end{subfigure}
    \begin{subfigure}{0.37\textwidth}
        \includegraphics[width=\linewidth]{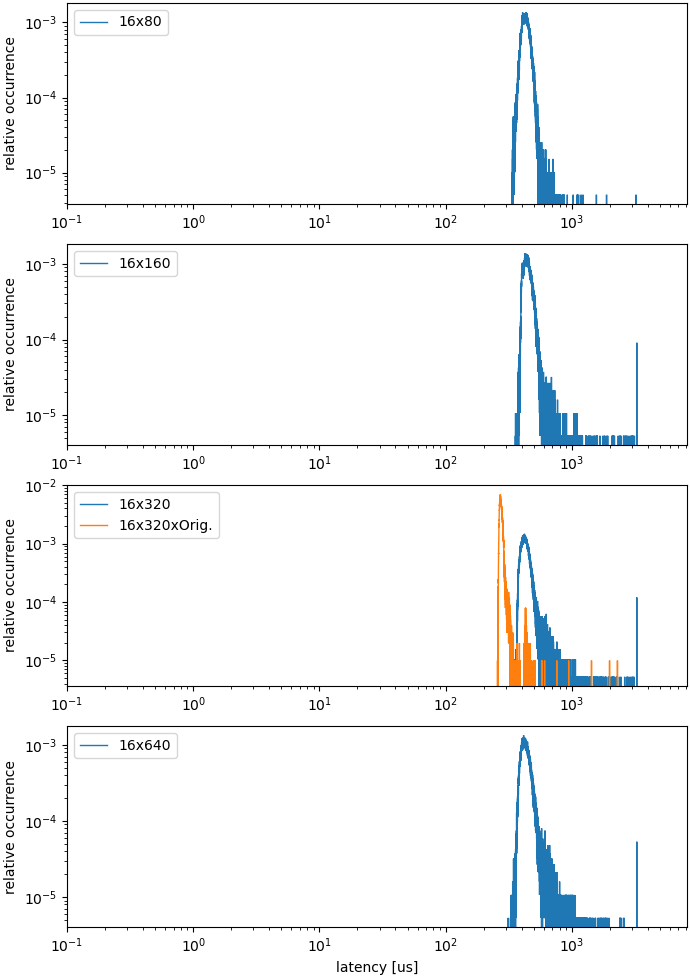}
        \caption{Baseline results.\label{fig:baselinelatencies}}
    \end{subfigure}
    \caption{IMF and baseline test runs with latency distributions for four frames sizes: 16$\times$80, 16$\times$160, 16$\times$320, and 16$\times$640 from top to bottom respectively.}
    \label{fig:latencies}
\end{figure}

The latency histograms that underlie these summary statistics are given in Fig.~\ref{fig:latencies} as well as equivalent IMF runs (a) and baseline runs (b) for image sizes as indicated in the figures.
For the SLAC S3AI host we show the frequency distribution of latencies of the IMF and baseline test runs in Figures \ref{fig:IMFlatencies} and \ref{fig:baselinelatencies} respectively.  


As a demonstration of generalization, we measured across both an in-house Ultrata lab based virtual machine environment versus the bare metal machine performance in the SLAC S3AI testbed. 
The lower ratio at SLAC for the speedup, 78.2 versus 127.6, compared to the virtual environment was likely driven by the stronger baseline performance on SLAC’s bare-metal NVMe system; the baseline at SLAC was approximately 74\% faster on the Xeon+NVMe host than it was on the VM-backed rotational storage while the IMF performance remained within a 6.4\% difference.

\section{Discussion}

The most striking observation in Figure ~\ref{fig:latencies} is the significant improvement in latency, and therefore streaming throughput.
Of particular note is that current efforts at scientific user facilities like the LCLS-II will be reducing the image representation for high frame rate measurement on-board of the detectors themselves.
Under such optimizations, ASIC and FPGA-based compression before moving the images off of the detector will make the single frame size of 16$\times$80 for each ``tile'' of a multi-tiled detector more common than the enormous images that actually come as combinations of multiple detectro segments.
As seen from the top row of Figure ~\ref{fig:IMFlatencies} (log-log scale), the peak of the distribution sits at only 1 microsecond; the mode of the distribution is compatible with one million frames per second.
The bottom row with an image size of 16$\times$640 shows a mode that is at or below 10$\mu$s which would be compatible with the current maximum operation of 90 thousand shots per second of the LCLS-II xFEL.
Although the team is now investigating ways to improve the longer latency tails of these distributions, we note that even with the current implementation at SLAC's S3AI testbed, we are already compatible with 100kHz image acquisition so long as a ring buffer can be instantiated to handle the outlier delays.

The reduced ``improvement'' of the IMF over baseline comparing the 78$\times$ IMF/baseline for SLAC versus 128$\times$ for the VM instance at Ultrata's in-house lab is more an indication of the baseline performance than the reliance of IMF on hardware implementation.
Near-memory write paths are largely insensitive to the underlying storage medium because they bypass the OS kernel path.
This reduces the differentiation between the SLAC NVMe system versus the spinning-disk storage for the Ultrata VM system for the IMF case while for the baseline case the performance of SLAC NVMe setup is disproportionately higher than the spinning-disk based setup. \cite{1}\cite{3}

Though running on slower DDR4-2666 MT/s memory, the use of the intelligent memory fabric allows two orders of magnitude in latency and throughput advantage by addressing the architectural gap between legacy file storage and purpose-built memory fabric that is optimized for streaming AI.\cite{17} 
A write path operating up to one million frames per second can absorb burst arrivals, support concurrent readers without queuing pressure, and maintain $\mu$s-per-frame latency that are well below the time budget for real-time AI systems.
In critical infrastructure real-time control systems such as particle accelerators and fusion reactors, such improved latency ensures that real-time streaming signal input and facility control inference output will avoid the loss of input relevancy that is an often unidentified consequence of longer latencies in the acquisition pipeline. \cite{7} 
The conventional, baseline path measured here operated at only a few thousand frames per second, e.g.~latencies just under the millisecond range. 
Millisecond latencies impose an acquisition ceiling that forces the inference pipeline architect to choose between reducing the source frame rate, increasing on-path buffering, or accepting data loss. \cite{2}\cite{8} 
In the SLAC S3AI context specifically, where the target is batch-size-one inference at 1 million frames per second, the ingestion path must be capable of keeping pace with acquisition or our inference-side optimizations are moot. \cite{19}


\section{Conclusion}
The SLAC S3AI performance tests reported here address a structural gap in the streaming AI literature: substantial research attention has gone to model-serving optimization but significantly less attention has been paid to the loss of input feature relevancy due to write-path ingestion bottleneck. \cite{7}\cite{11} 
Our measured improvement of the Intelligent Memory Fabric sustaining hundreds of thousands of frames per second, up to one million FPS, compared to a baseline of only a few thousand under identical workload and timing conditions is sufficiently large to change the design space for streaming AI pipelines that target ultra-high rate signal streams. 
In the context of SLAC's LCLS-II data challenge of ``batch-size-one'' inference at one million frames per second---over a terabyte-per-second data stream---Ultrata's IMF provides a credible path for next-generation streaming AI infrastructure. \cite{3}\cite{4} 
Consistent with the emergence of near-memory computing research, as model arithmetic becomes computationally cheaper and thus we enable data rates to rise commensurately, the systems-level bottleneck will migrate toward the data movement and write-path throughput.  
Architectures that address that migration directly will determine the ceiling of what streaming AI can practically achieve. \cite{13}\cite{15}

The practical impact is substantial and far reaching. 
By sustaining signal ingestion that is between 78$\times$ and 128$\times$ faster than the convention baseline while holding write latency in the microsecond range, the IMF converts what had been an intractable data-movement bottleneck into a tractable engineering challenge.  
It could alleviate budgets from an expected exponential need for continual storage and both network and compute over-provisioning.
It also could allow capital to be redirected from infrastructure remediation toward product development and revenue-generating AI initiatives. 
Furthermore, IMF’s near-memory architecture extends the useful service life of existing compute investments that would otherwise require early retirement or costly upgrades. 
Although not explicitly demonstrated here, being reserved for future work, the burden that post quantum cryptography and zero trust security puts on traditional systems is also ameliorated by the dramatic performance gains demonstrated during testing. 
In fact, the fabric is based on a secure-by-design architecture that supplies enterprise-grade cyber-defense by preventing buffer overflow attacks at the memory level. 
Ongoing work is exploring how the fabric-wide data coherency can enable quantum-secure sharing across disparate compute resources that would be pooled as if into a single, unified, secure federated computing environment.

Data relevancy, recency to inference out, is an inference correctness factor rather than simply a performance metric. \cite{7} 
The few $\mu$s per-frame write latency for IMF supports a signal ingestion immediacy of live signals for control system inference.  
This $\sim100\times$ speedup provides substantially more of the total latency budget to be reserved for improved downstream feature computation, inference model expressivity, and control action complexity.\cite{7}
Beyond that, bringing the entire latency budget down into the microsecond regime allows for AI-enabled control systems to tackle problems that require human-level reasoning but driving control actuators at truly super-human rates.
In times of critical and life threatening decision making, humans experience perceived time-dilation in order to act significantly faster than the event is unfolding; now imagine that but 100$\times$ faster still.
What was previously the realm of science fiction becomes a commonplace reality.

\section{Acknowledgements}

This material is based upon work supported by the U.S. Department of Energy, Office of Science, Office of Advanced Scientific Computing Research, as part of the Genesis Mission under the American Science Cloud project award number DE-SCL0000151.
It leveraged the SLAC Sandbox for Streaming AI (S3AI), a testbed for sensor-to-actions ML-accelerated computational streams, itself supported originally via internal SLAC Lab Directed Research and Development (LDRD) funding and more recently as an Infrastructure Partnership capability of the American Science Cloud.

\section{Author Declarations}
This report was prepared as an account of work sponsored by an agency of the United States Government. 
Neither the United States Government nor any agency thereof, nor any of their employees, makes any warranty, express or implied, or assumes any legal liability or responsibility for the accuracy, completeness, or usefulness of any information, apparatus, product, or process disclosed, or represents that its use would not infringe privately owned rights. 
Reference herein to any specific commercial product, process, or service by trade name, trademark, manufacturer, or otherwise does not necessarily constitute or imply its endorsement, recommendation, or favoring by the United States Government or any agency thereof. 
The views and opinions of authors expressed herein do not necessarily state or reflect those of the United States Government or any agency thereof.

The authors acknowledge the initial use of generative AI tools only for the initial draft of the manuscript.
Numerous careful human only proofreading and language refinement iterations between co-authors reorganized and rewrote the bulk of the manuscript throughout the preparation process.
Generative AI tools have also been used in the software development process for the test harness and design of the emitted artifacts and file structures as well as some of the IMF software layers themselves.

\bibliography{references/Coffee,references/IMF,references/misc}

@article{Nick2018,
	author = "N. Hartmann and G. Hartmann and R. Heider and M. S. Wagner and M. Ilchen and J. Buck and A. Lindahl and C. Benko and C. Bostedt and J. Gruenert and J. Krzywinski and J. Liu and A. Lutman and A. Marinelli and T. Maxwell and A. Miahnahri and S. Moeller and M. Planas and J. Robinson and J. Viefhaus and T. Feurer and R. Kienberger and R. N. Coffee and W. Helml",
	title = {Attosecond time–energy structure of X-ray free-electron laser pulses},
	journal = {Nat. Photon.},
	year = {2018},
	pages = {215}, 
	url = {https://doi.org/10.1038/s41566-018-0107-6},
	doi = {10.1038/s41566-018-0107-6},
	volume = {12}
}

@inproceedings{1,
   author = {Horchidan, Radu-Cristian and others},
   title = {Crayfish: Navigating the Labyrinth of Machine Learning Inference in Stream Processing},
   booktitle = {Proceedings of the International Conference on Extending Database Technology (EDBT)},
   url = {https://openproceedings.org/2024/conf/edbt/paper-156.pdf},
   year = {2024},
   type = {Conference Proceedings}
}

@misc{2,
   author = {{Confluent}},
   title = {Why Real-Time Stream Processing Beats Batch {ETL} for {AI} Data Freshness in 2026},
   journal = {Confluent Blog},
   month = {May},
   year = {2026},
   type = {Web Page}
}

@misc{3,
   author = {{SLAC Machine Learning Initiative}},
   title = {{LCLS} -- Machine Learning at {SLAC}},
   institution = {SLAC National Accelerator Laboratory},
   url = {https://ml.slac.stanford.edu/science/lcls},
   year = {2024},
   type = {Web Page}
}

@article{4,
   author = {Nirmal, Niba Audrey},
   title = {{SLAC}'s New {X}-Ray Laser Data System Will Process a Million Images a Second},
   journal = {Phys.org},
   month = {Feb. 18},
   url = {https://phys.org/news/2021-02-slac-x-ray-laser-million-images.html},
   year = {2021},
   type = {Magazine Article}
}

@misc{7,
   author = {{AutoMQ}},
   title = {{AI} Data Freshness {SLA}s: How to Design Streaming Backbones},
   journal = {AutoMQ Blog},
   month = {June},
   url = {https://www.automq.com/blog/ai-data-freshness-slas-streaming-backbones},
   year = {2026},
   type = {Web Page}
}

@inproceedings{8,
   author = {Zhao, M. and Agarwal, N. and Basant, A. and Gedik, B. and Pan, S. and Ozdal, M. and Komuravelli, R. and Pan, J. and Bao, T. and Lu, H. and Narayanan, S. and Langman, J. and Wilfong, K. and Rastogi, H. and Wu, C.-J. and Kozyrakis, C. and Pol, P.},
   title = {Understanding Data Storage and Ingestion for Large-Scale Deep Recommendation Model Training: Industrial Product},
   booktitle = {Proc. 49th Annu. Int. Symp. Computer Architecture (ISCA)},
   publisher = {ACM},
   address = {New York, NY, USA},
   pages = {1--16},
   month = {Jun.},
   DOI = {10.1145/3470496.3533044},
   year = {2022},
   type = {Conference Proceedings}
}

@article{9,
   author = {Blaschke, J. P. and Brewster, A. S. and Paley, D. W. and others},
   title = {Real-time {XFEL} Data Analysis at {SLAC} and {NERSC}: A Trial Run of Nascent Exascale Experimental Data Analysis},
   journal = {Concurrency and Computation: Practice and Experience},
   DOI = {10.1002/cpe.8019},
   year = {2024},
   type = {Journal Article}
}

@techreport{10,
   author = {Kartik, Vijay},
   title = {Using {HDF5} as a Serialization Format -- First Impressions},
   institution = {Deutsches Elektronen-Synchrotron (DESY)},
   url = {https://www.hdfgroup.org/wp-content/uploads/2021/07/VijayKartik_HDF5_Serialization.pdf},
   year = {2021},
   type = {Report}
}

@misc{11,
   author = {{NERSC}},
   title = {{NERSC} and {HDF} Group Optimize {HDF5} Library to Improve {I/O} Performance},
   journal = {NERSC Center News},
   url = {https://www.nersc.gov/news-publications/nersc-news/nersc-center-news/nersc-and-hdf-group-optimize-hdf5-library-to-improve-i-o-performance/},
   year = {n.d.},
   type = {Web Page}
}

@article{12,
   author = {Kuchnik, Michael and Amvrosiadis, George and Smith, Virginia},
   title = {Progressive Compressed Records: Taking a Byte out of Deep Learning Data},
   journal = {Proceedings of the VLDB Endowment},
   volume = {14},
   number = {11},
   pages = {2627--2641},
   DOI = {10.14778/3476249.3476308},
   year = {2021},
   type = {Journal Article}
}

@mastersthesis{13,
   author = {Nouripayam, M.},
   title = {Near-Memory Computing Architectures for Scalable Edge {AI} Applications},
   school = {Lund University},
   month = {Nov.},
   url = {https://www.lunduniversity.lu.se/publication/73947649-6ca2-4dd3-94fe-36ec148841cd},
   year = {2025},
   type = {Thesis}
}

@article{14,
   author = {Murmann, B. and others},
   title = {Overflow-free Compute Memories for Edge {AI} Acceleration},
   journal = {ACM Transactions},
   DOI = {10.1145/3609387},
   url = {https://dl.acm.org/doi/10.1145/3609387},
   year = {2023},
   type = {Journal Article}
}

@misc{15,
   author = {{Plavno}},
   title = {Bandwidth-First Exascale {AI} Architecture},
   journal = {Plavno Insights},
   month = {June},
   url = {https://plavno.io/company/insights/bandwidth-first-exascale-ai-architecture},
   year = {2026},
   type = {Web Page}
}

@article{16,
   author = {Norgren, V.},
   title = {Attention Once Is All You Need: Efficient Streaming Inference with Stateful Transformers},
   journal = {LayerScale / arXiv},
   month = {May},
   url = {https://arxiv.org/html/2605.13784v1},
   year = {2025},
   type = {Journal Article}
}

@misc{17,
   author = {Huyen, C.},
   title = {Streaming-First Infrastructure for Real-Time Machine Learning},
   journal = {InfoQ},
   month = {Aug.},
   url = {https://www.infoq.com/articles/streaming-first-real-time-ml/},
   year = {2022},
   type = {Web Page}
}

@article{19,
   author = {Bagui, S. and Jin, K.},
   title = {A Survey of Challenges Facing Streaming Data},
   journal = {Transactions on Machine Learning and Artificial Intelligence},
   volume = {8},
   number = {4},
   pages = {63--73},
   DOI = {10.14738/tmlai.84.8579},
   year = {2020},
   type = {Journal Article}
}

@article{20,
   author = {Castro, F. and Zheng, W. and Chung, J. and Foster, I. and Kettimuthu, R.},
   title = {To Stream or Not to Stream: Towards a Quantitative Model for Remote {HPC} Processing Decisions},
   journal = {arXiv preprint arXiv:2509.19532},
   url = {https://arxiv.org/abs/2509.19532},
   year = {2025},
   type = {Preprint}
}

@inproceedings{21,
   author = {Nie, L. and Ding, Z. and Hu, E. and Jermaine, C. and Chaudhuri, S.},
   title = {Online Cascade Learning for Efficient Inference over Streams},
   booktitle = {Proc. 41st Int. Conf. Machine Learning (ICML)},
   url = {https://arxiv.org/abs/2402.04513},
   year = {2024},
   type = {Conference Proceedings}
}

@misc{23,
   author = {Coffee, Ryan},
   title = {{CookieSimSlim}},
   howpublished = {\url{https://github.com/ryancoffee/CookieSimSlim}},
   note = {Pinned upstream detector simulation package version 2.0.0},
   url = {https://github.com/ryancoffee/CookieSimSlim},
   type = {Computer Program}
}

@inproceedings{24,
   author = {Isenko, Alexander and Mayer, Ruben and Jedele, Jeffrey and Jacobsen, Hans-Arno},
   title = {Where Is My Training Bottleneck? Hidden Trade-Offs in Deep Learning Preprocessing Pipelines},
   booktitle = {Proceedings of the 2022 International Conference on Management of Data},
   pages = {1825--1839},
   publisher = {Association for Computing Machinery},
   DOI = {10.1145/3514221.3517848},
   year = {2022},
   type = {Conference Paper}
}

@article{25,
   author = {Mohan, Jayashree and Phanishayee, Amar and Raniwala, Ashish and Chidambaram, Vijay},
   title = {Analyzing and Mitigating Data Stalls in DNN Training},
   journal = {Proceedings of the VLDB Endowment},
   volume = {14},
   number = {5},
   pages = {771--784},
   DOI = {10.14778/3446095.3446100},
   year = {2021},
   type = {Journal Article}
}

@misc{S3DF,
    title = {SLAC Shared Scientific Data Facility (S3DF) at SLAC National Accelerator Laboratory},
    url = {s3df.slac.stanford.edu}
}

\end{document}